\documentclass[10pt,twocolumn,letterpaper]{article}
\usepackage[pagenumbers]{iccv}
\usepackage[T1]{fontenc}

\usepackage{tgtermes}

\usepackage{balance}
\usepackage{tabularx,colortbl,multirow}
\definecolor{HeadBlue}{HTML}{DCE6F1}
\definecolor{OursBlue}{HTML}{EBF1F7}
\definecolor{FocusGold}{HTML}{FFF6DC}
\definecolor{FocusGreen}{HTML}{DCEED7}
\definecolor{TableRule}{HTML}{667987}
\definecolor{Gain}{HTML}{137045}
\definecolor{Loss}{HTML}{B23930}
\newcolumntype{Y}{>{\centering\arraybackslash}X}
\newcommand{\tstyle}{\small\setlength{\tabcolsep}{3pt}\renewcommand{\arraystretch}{1.15}\arrayrulecolor{TableRule}\setlength{\arrayrulewidth}{.34pt}}

\newcommand{\gain}[1]{\textcolor{Gain}{\bfseries #1}}
\newcommand{\loss}[1]{\textcolor{Loss}{\bfseries #1}}

\definecolor{iccvblue}{rgb}{0.21,0.49,0.74}
\usepackage[breaklinks,colorlinks,allcolors=iccvblue]{hyperref}
\def\paperID{0000}
\def\confName{ICCV}
\def\confYear{2025}

\newcommand{\fig}[1]{Fig.~\ref{fig:#1}}
\newcommand{\tab}[1]{Table~\ref{tab:#1}}
\title{RIVE: Can Image Editors Learn to Act Across Worlds?}
\hypersetup{pdfauthor={Pengfei Wei, Yangen Zhang},pdftitle={RIVE: Can Image Editors Learn to Act Across Worlds?}}
\newcommand{\riveauthor}[3]{%
  \begin{tabular}{@{}c@{}}
  {\large #1}\\[-1pt]
  {\normalsize #2}\\[-2pt]
  {\small\ttfamily\href{mailto:#3}{#3}}
  \end{tabular}}
\author{\riveauthor{Pengfei Wei}{Sun Yat-sen University}{weipf@mail2.sysu.edu.cn}
\hspace{46pt}
\riveauthor{Yangen Zhang}{Beihang University}{sy2505311@buaa.edu.cn}}
\begin{document}
\maketitle

\begin{abstract}
Image editors can depict how a scene would look after a requested manipulation. Can robots draw on this pretrained knowledge to achieve the same change through continuous actions? We introduce \textbf{RIVE} (\textbf{R}epurposing \textbf{I}mage Editors for \textbf{V}isual \textbf{E}mbodiment), a framework for multitask control. Its \textbf{Edit-to-Action} (\textbf{E2A}) architecture treats an instruction as a request to edit the current scene. Language specifies the desired relationship between objects, and visual feedback guides the robot toward it. Qwen3.5-4B decomposes a long-horizon task into stage instructions. RIVE uses intermediate features from a frozen image editor to identify which instances serve as the manipulated and reference objects and to track them as they move. A recurrent planner learns to generate actions from future motion in demonstration videos and switches instructions as the task progresses. In stacking experiments, we hold object positions fixed and vary only the color order in the instruction. On 87\% of unseen layouts, the policy changes its first grasp with the instruction and selects the correct block for all three orders. By reusing existing weights and cached features, RIVE adapts jointly to stacking and sorting in just 0.74 GPU-hours. On a single A100, RIVE generates 32.35 action steps per second, meeting the throughput requirement for real-time control. Code is available at \mbox{\href{https://github.com/S1inetzz/RIVE}{\small\texttt{https://github.com/S1inetzz/RIVE}}}.
\end{abstract}

\begin{figure*}[t]
\centering
\includegraphics[trim=1 1 2 1,clip,width=\textwidth]{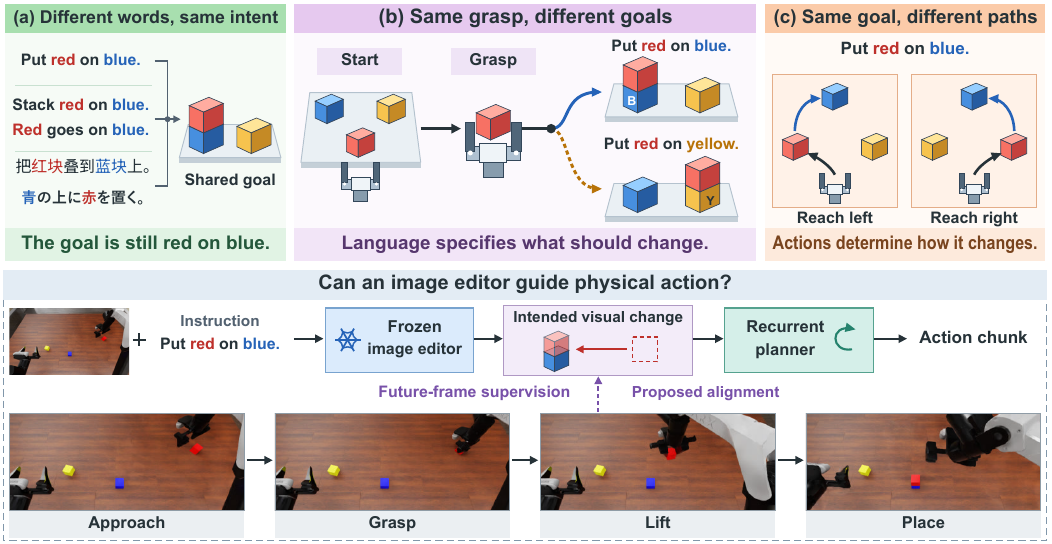}
\caption{\textbf{Language specifies a goal relation that can be achieved along different paths.} (a) Different languages and phrasings express the same goal of stacking the red block on the blue one. (b) Changing the base from blue to yellow preserves the grasp but changes the placement location. (c) Moving the red block to a different starting position changes the approach direction while preserving the final stacking relation. The lower panel illustrates how image editing informs action generation. A frozen editor extracts instruction-dependent visual features from which a recurrent planner predicts action chunks. The video sequence follows the arm from approach to placement. The dashed purple line illustrates the hypothesis that feature changes in future frames can align the edit direction with the demonstrated change.}
\label{fig:1}
\end{figure*}

\section{Introduction}
\label{sec:intro}
People often tell a robot what they want to happen and leave the choice of actions to the robot. This poses a challenge for robots that learn from demonstrations. Two instructions may specify entirely different goals even when the first few demonstrated actions are nearly identical. How can a robot retain that distinction and act on it when the paths diverge?

Tabletop stacking lets us vary wording, object roles, and scene layout independently to identify when language begins to influence action. As shown in \fig{1}a, several languages can express the intent to stack the red block on the blue one. If the yellow block becomes the base, the arm must still grasp the red block first. Only then do the paths toward the two bases diverge (\fig{1}b). Conversely, moving the red block from left to right while keeping the goal relation fixed changes the direction of the reach (\fig{1}c). This explains why a policy that accurately imitates a grasp may still place the object in the wrong location.

A robot that first identifies which object relation must change can keep distinct placement goals in mind even when the grasps coincide. Image editors can already change the content of an image in response to language~\cite{instruct,edit}. Given an initial view and an editing instruction, an editor can depict the relationship between objects after the manipulation. This motivates us to extract cues about the goal relation from the editor's intermediate representations so that the robot can use its limited demonstrations to learn how to achieve that relation.

Once the robot knows the goal relation, it must determine how far the manipulation has progressed. Demonstration videos provide two cues. The final frame of each stage shows the resulting object relation, while successive frames record how the arm approaches, grasps, and moves the object. Even for the same goal, occlusion or a missed grasp can change how much time the remaining actions require. In a sequence of manipulations, the object just placed may also become the reference for the next stage. The executor must retain object identities and use scene feedback to decide when to advance.

We propose Edit-to-Action (E2A), the architecture underlying our multitask control framework RIVE. A high-level planner decomposes a long-horizon task into natural language instructions that describe changes to the scene. With a frozen image editor, the executor identifies the specific instances that serve as the manipulated and reference objects in each instruction. It learns from demonstration videos how to achieve the goal relation through continuous actions. During execution, a recurrent planner adjusts its actions using prior progress and the latest observation, switching instructions once visual feedback confirms that the goal has been reached.

We make the following contributions.
\begin{itemize}
\item We demonstrate that \textbf{natural language directly influences grasp selection}. With the object layout fixed, changing only the requested stacking order changes which object the robot grasps first.
\item We introduce the Edit-to-Action architecture, which reuses the pretrained knowledge of a frozen image editor to jointly adapt a multitask policy at \textbf{low training cost}.
\item RIVE \textbf{generalizes across layouts}, achieving similar target matching rates on unseen and training layouts while retaining most of its stacking skills after joint training.
\item RIVE achieves the throughput needed for \textbf{real-time action generation} on a single GPU. Even at stage transitions, measured inference latency falls below the time it takes to execute an action chunk.
\end{itemize}

\section{Related Work}

\noindent\textbf{Action sequences and closed-loop control.}
Predicting several actions jointly helps robots maintain smooth motion. ACT~\cite{act} divides bimanual manipulation into action chunks, while Diffusion Policy~\cite{diffusion} combines action diffusion with receding-horizon planning to revise subsequent motion as new observations arrive. Following this line of work, $\pi_0$~\cite{pi} generates continuous actions through flow matching, and OpenVLA-OFT~\cite{oft} explores how parallel decoding affects execution efficiency. An action chunk defines the horizon of a single prediction but provides no direct criterion for deciding when an instruction is complete. RIVE carries a planning state across decisions and uses visual feedback to determine when to end the current stage and switch instructions.

\noindent\textbf{Language instructions and object roles.}
When a single policy handles multiple tasks, action selection also depends on how language refers to specific objects in the scene. VIMA~\cite{vima} uses multimodal prompts to represent diverse manipulation tasks in a common format. OpenVLA~\cite{openvla} transfers semantic knowledge from a pretrained vision-language model to robot control. Using counterfactual instructions, Fang et al.~\cite{counter} found that policies sometimes repeat actions associated with a familiar scene even after the instruction changes. Episode success alone makes it difficult to distinguish selecting the wrong object initially from losing track of the target during execution. RIVE represents the manipulated and reference objects as an ordered pair of instances. We examine role selection under changes in instruction separately from identity preservation after objects move.

\noindent\textbf{Generative vision models for robot control.}
Visual generative models offer another way to track objects and predict scene changes. InstructPix2Pix~\cite{instruct} and Qwen-Image-Edit~\cite{qwen,edit} modify an input image according to an instruction. Tang et al.~\cite{dift} found that intermediate diffusion features can establish spatial correspondences across images. For robotic manipulation, UniPi~\cite{unipi} generates a video from text and infers actions from adjacent frames. SuSIE~\cite{susie} uses an image editor to generate intermediate goal images that guide a low-level policy through the task. Both approaches use synthesized images as the interface between planning and control, making image generation part of the decision process. RIVE uses the editor's instruction-conditioned intermediate features directly for object association and action prediction, bypassing goal image generation.

\begin{figure*}[t]
\centering
\includegraphics[trim=10 10 10 9,clip,width=\textwidth]{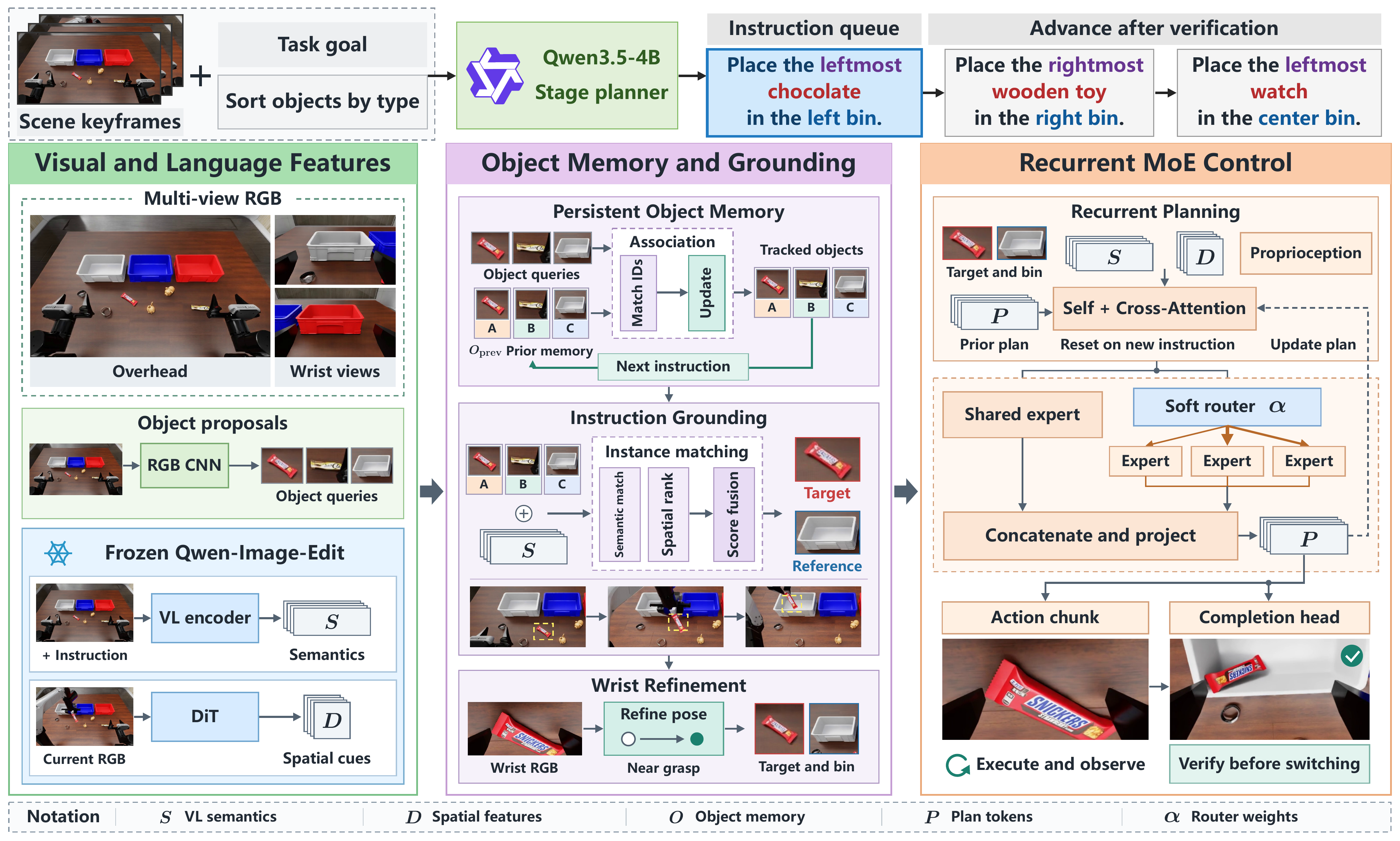}
\caption{\textbf{Stagewise closed-loop control in RIVE.} At the top, Qwen3.5-4B generates ordered instructions from a scene keyframe and a task goal. On the left, a detector extracts object candidates from multiple views. The frozen image editor uses the current instruction to produce semantic features $S$ and spatial features $D$. In the center, object memory $O$ maintains instance identities across frames. The grounding module selects the manipulated and reference objects, and wrist views refine the grasp location at close range. On the right, the recurrent planner integrates object information, proprioception, and planning memory $P$. It combines expert outputs using routing weights $\alpha$ and generates an action chunk. After execution, the system uses the completion prediction and visual verification to decide whether to switch instructions. A switch preserves object memory and resets planning memory.}
\label{fig:2}
\end{figure*}

\section{The Edit-to-Action (E2A) Architecture}
\label{sec:method}
As shown in \fig{2}, RIVE decomposes a long-horizon task into a sequence of scene changes specified in language. The high-level planner sets the goal for each stage, and the frozen image editor provides semantic and spatial cues. The instruction grounding module selects the manipulated and reference objects, and object memory tracks both throughout execution. The recurrent planner uses this information to generate action chunks and decides when to switch instructions based on execution feedback.

\subsection{From Task Goals to Stage Instructions}
A long-horizon task involves multiple object interactions. For each interaction, the high-level planner must specify a goal that the robot can recognize in the scene. Let $G$ denote the task description, $I_{\mathrm{key}}$ a scene keyframe, and $\mathcal{P}$ the high-level planner implemented by Qwen3.5-4B. The planner produces an ordered sequence of $M$ natural language instructions
\begin{equation}
 (c_1,\ldots,c_M)=\mathcal{P}(G,I_{\mathrm{key}}).
\end{equation}
Each instruction $c_k$ specifies the object to manipulate and the goal relation for stage $k$. The executor determines the duration of the stage from its progress.

In the sorting task in \fig{2}, the planner first directs the robot to put the leftmost chocolate in the left basket and then specifies where the remaining items should go. If the robot misses a grasp, the executor can continue to adjust its position without changing the task order.

\subsection{From Editing Instructions to Scene Representations}
\label{sec:direction}
To execute a stage instruction, the robot must identify goal-relevant changes in the scene. An image editor incorporates the instruction into its visual features before generating an image. We hypothesize that the feature shift induced by a change in instruction reflects the desired change in the scene. The lower panel of \fig{1} illustrates how future demonstration frames can test this hypothesis.

RIVE reads intermediate representations directly from the frozen editor. Let $t$ index decisions, $\tau_k$ denote the first decision of stage $k$, $I_t$ denote the set of observations from the main and wrist cameras, and $I_t^{\mathrm{main}}$ denote the main view. At the start of the stage, the vision-language encoder $\mathcal{E}_{\mathrm{sem}}$ extracts a semantic representation $S_k$ given by
\begin{equation}
 S_k=\mathcal{E}_{\mathrm{sem}}(I_{\tau_k}^{\mathrm{main}},c_k).
\end{equation}
$S_k$ preserves the correspondence between the instruction and the initial scene, allowing the executor to identify the target from its original description even after it moves.

As the arm approaches the object, the grasp location and occlusion patterns change continuously. At each decision, the editor $\mathcal{E}$ extracts spatial features $D_t$ and current semantic features $L_t$ from the latest multiview observations according to
\begin{equation}
 (D_t,L_t)=\mathcal{E}(I_t,c_k).
\end{equation}
These features convey the current spatial layout and instruction-relevant information to the controller without generating or decoding a goal image.

\begin{figure*}[t]
\centering
\includegraphics[trim=22 46 25 43,clip,width=\textwidth]{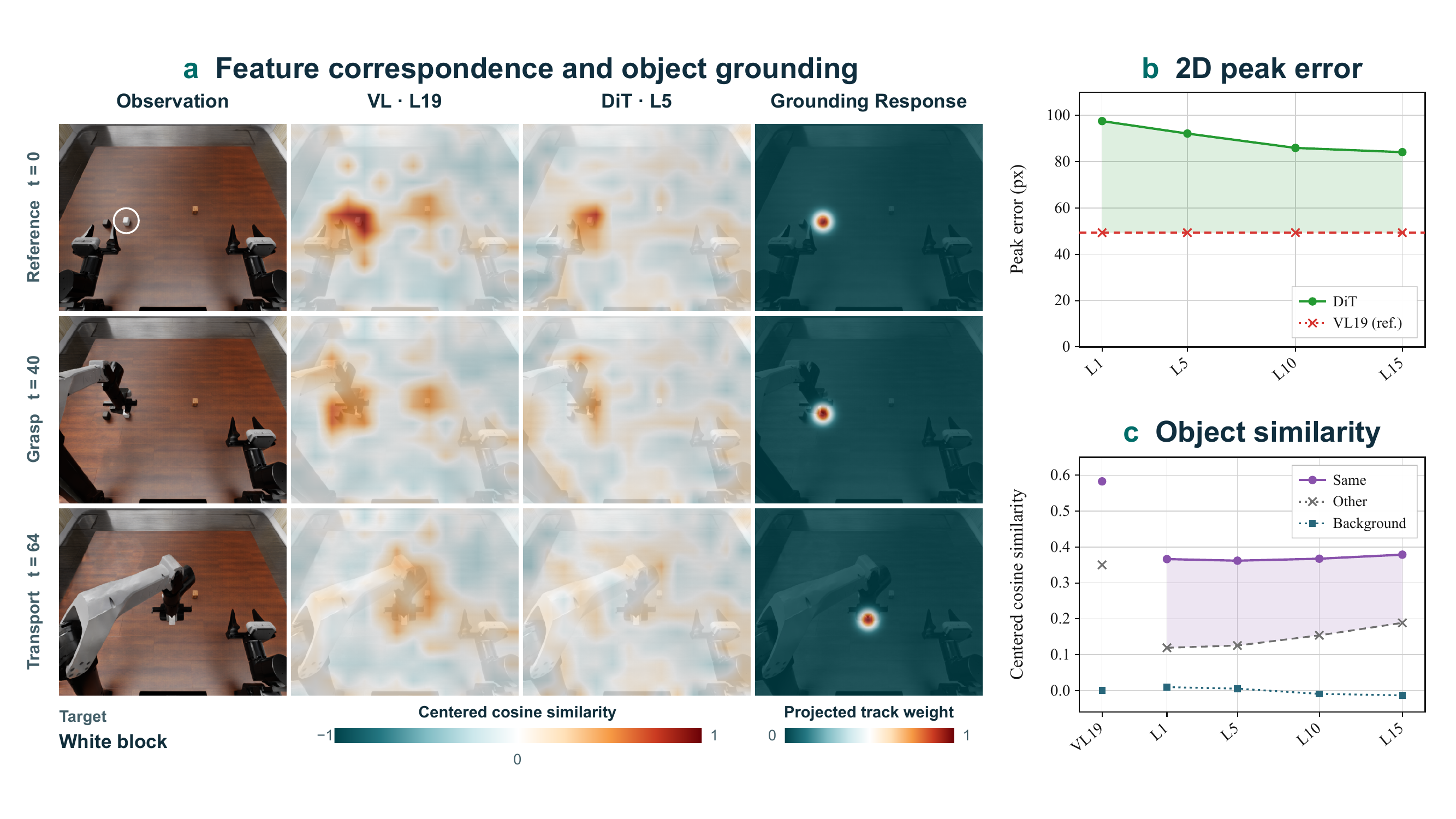}
\caption{\textbf{Cross-frame correspondence in frozen features and object tracking.} (a) In layout 79, the expert moves the white block toward the center of the table. The circle marks the initial reference object. VL and DiT show centered cosine similarity to the initial features. The last column projects the tracking weights derived jointly from three views, the instruction, and the observation history, with Gaussian smoothing. (b) Pixel distance from the response peak to the projected object center. (c) Mean similarity for the target, other blocks, and background. Statistics cover 1,100 subsequent observations from 100 expert trajectories. Shading indicates differences between curves.}
\label{fig:3}
\end{figure*}

\subsection{Instruction Grounding and Persistent Object Memory}
To grasp an object using the scene representation, the executor must select a specific instance among several candidates and preserve its identity as it moves. Let $B_t$ denote the candidates extracted by the visual detector from the current observation. Each candidate includes appearance, position, and confidence. The update to object memory $O_t$ uses the association operator $\mathcal{T}$ and takes the form
\begin{equation}
 O_t=\mathcal{T}(O_{t-1},B_t).
\end{equation}
$\mathcal{T}$ combines appearance similarity and spatial distance to associate current detections with existing tracks, linking observations of the same object before and after a temporary occlusion. \fig{3} shows how this association maintains the target track when the gripper occludes the object.

The grounding module $\mathcal{G}$ then assigns the roles of manipulated and reference object. Let $i_k$ and $j_k$ denote their respective identity indices in object memory, and let $R_t$ denote the ordered pair of instance states. We assign roles and read out their states as follows.
\begin{equation}
\begin{aligned}
 (i_k,j_k)&=\mathcal{G}(O_{\tau_k},S_k,D_{\tau_k}),\\
 R_t&=(O_t[i_k],O_t[j_k]).
\end{aligned}
\end{equation}
The ordered pair specifies which object to move and which to use as the placement reference. Observations update the instance states. As shown in \fig{4}, reversing the roles changes the manipulation target even when the objects remain in place.

When several objects of the same category appear in a scene, the grounding module distinguishes them by semantic match, left-to-right order, and neighborhood relations. In \fig{2}, the leftmost chocolate may change its relative position once lifted. Retaining the selected identity prevents the executor from switching to another chocolate. During the final approach to a grasp in sorting, the executor also combines local wrist camera observations with the end-effector pose to refine the position of the manipulated object.

\subsection{Recurrent Planning and Continuous Action Generation}
Object memory records where objects are, but the planner must also determine how far the current manipulation has progressed. RIVE carries the planning state across decisions within an instruction. When the instruction changes, it retains object memory and resets the planning state. Let $P_t$ denote the planning state after decision $t$ and $P_{\mathrm{start}}$ the initial state of a stage. The input state $P_t^{\rm in}$ is
\begin{equation}
 P_t^{\rm in}=
 \begin{cases}
 P_{\mathrm{start}},&t=\tau_k,\\
 P_{t-1},&t>\tau_k.
 \end{cases}
 \label{eq:reset}
\end{equation}
This lets the robot use the block it just placed as the base for the next stage while planning its next move around a new grasp target.

Let $q_t$ denote the proprioceptive state of the joints and grippers of both arms. At the start of the stage, $S_k$ and $R_{\tau_k}$ jointly encode the goal representation $C_k$. We denote the current decision input by $X_t=(C_k,R_t,D_t,L_t,q_t)$. The recurrent planner $\mathcal{F}$ updates the state, and the action decoder $\mathcal{A}$ predicts the action chunk $\hat A_t$ from it. These operations take the form
\begin{equation}
 P_t=\mathcal{F}(P_t^{\rm in},X_t),\quad
 \hat A_t=\mathcal{A}(P_t,X_t).
\end{equation}
The planning state carries progress from earlier decisions into the current chunk, while fresh observations allow the arm to correct its motion at the next decision.

The planner combines a shared expert with softly routed experts to capture both motion patterns common to multiple tasks and the specific demands of each task. Let $u$ denote the planning vector after integrating the observation, $E_s$ the shared expert, $E_j$ the $j$th routed expert, and $\alpha_j(u)$ its weight. With $K$ routed experts and a projection $W$ that combines their outputs with the shared output, the expert branch returns
\begin{equation}
 W\!\left[E_s(u),\,\alpha_1(u)E_1(u),\ldots,\alpha_K(u)E_K(u)\right].
\end{equation}
Brackets denote concatenation. The shared branch contributes to every decision, while the contributions of the other branches vary with the planning state and the scene.

\begin{table*}[t]
\centering
\caption{\textbf{Per-task results for the top 20 non-Agent entries on the RoboDojo simulation leaderboard and for RIVE.} We filter the official leaderboard~\cite{board} to retain non-Agent entries and rank them by overall simulation score in descending order. Each task reports mean score (out of 100) and episode success rate (\%). Boldface marks the best value in each column among the top 20 entries. The first task includes only the standard stacking variant. E2A denotes our Edit-to-Action architecture. We evaluate RIVE locally with supplied stage instructions for 75, 150, and 150 episodes, with limits of 550, 400, and 1,100 steps per episode, respectively.}
\label{tab:main}
\tstyle\renewcommand{\arraystretch}{1.06}\setlength{\tabcolsep}{2pt}
\begin{tabularx}{\linewidth}{c|>{\raggedright\arraybackslash}X|c|c|cc|cc|cc}
\hline
\rowcolor{HeadBlue}
 & & & & \multicolumn{2}{c|}{\footnotesize\bfseries Standard stacking} & \multicolumn{2}{c|}{\footnotesize\bfseries Language-guided stacking} & \multicolumn{2}{c}{\footnotesize\bfseries Language-guided sorting}\\
\rowcolor{HeadBlue}
\multirow{-2}{*}{\bfseries Rank} & \multirow{-2}{*}{\bfseries Method} & \multirow{-2}{*}{\bfseries Type} & \multirow{-2}{*}{\bfseries Overall} & Score & Success & Score & Success & Score & Success\\
\hline
1 & PhysBrain-1.5-VLA-3B & VLA & \textbf{50.47} & \textbf{98.87} & \textbf{99.00} & 6.93 & 5.00 & \cellcolor{FocusGold}3.20 & \cellcolor{FocusGold}1.00 \\
2 & GigaBrain-0.8-WAM-Preview & WAM & 45.38 & 96.60 & 96.00 & \textbf{94.00} & \textbf{94.00} & \cellcolor{FocusGold}3.13 & \cellcolor{FocusGold}2.00 \\
3 & WALL-WM-2.0-Preview & WAM & 44.80 & 91.87 & 91.00 & 15.20 & 14.00 & \cellcolor{FocusGold}4.13 & \cellcolor{FocusGold}1.00 \\
4 & Era0 & VLA & 43.80 & 88.47 & 86.67 & 15.07 & 10.67 & \cellcolor{FocusGold}5.67 & \cellcolor{FocusGold}\textbf{3.33} \\
5 & WorldScape Policy 2.5-Preview & WAM & 42.45 & 81.87 & 78.67 & 78.40 & 78.00 & \cellcolor{FocusGold}1.87 & \cellcolor{FocusGold}0.00 \\
6 & Motubrain 2.0 & WAM & 41.28 & 95.47 & 94.67 & 17.33 & 17.33 & \cellcolor{FocusGold}7.53 & \cellcolor{FocusGold}2.67 \\
7 & VPP2 & WAM & 39.26 & 88.47 & 86.67 & 13.60 & 12.67 & \cellcolor{FocusGold}5.27 & \cellcolor{FocusGold}2.00 \\
8 & Bagel-Robotics-1 & WAM & 38.65 & 84.13 & 81.33 & 8.53 & 7.33 & \cellcolor{FocusGold}6.27 & \cellcolor{FocusGold}2.67 \\
9 & Era0-Preview & VLA & 38.63 & 75.00 & 72.00 & 2.40 & 0.00 & \cellcolor{FocusGold}4.27 & \cellcolor{FocusGold}0.67 \\
10 & WALL-OSS-1.0-lite & VLA & 37.78 & 82.60 & 80.00 & 85.33 & 83.33 & \cellcolor{FocusGold}7.27 & \cellcolor{FocusGold}0.67 \\
11 & Awomo-0.5 & WAM & 35.34 & 78.07 & 74.67 & 14.67 & 11.33 & \cellcolor{FocusGold}\textbf{8.73} & \cellcolor{FocusGold}\textbf{3.33} \\
12 & SANA-Robot & WAM & 34.31 & 95.47 & 94.67 & 25.20 & 23.33 & \cellcolor{FocusGold}3.07 & \cellcolor{FocusGold}0.67 \\
13 & Simate-beta & VLA & 33.95 & 73.33 & 69.33 & 17.33 & 15.33 & \cellcolor{FocusGold}6.00 & \cellcolor{FocusGold}\textbf{3.33} \\
14 & Rex-M1 Preview & VLA & 33.79 & 54.60 & 48.00 & 2.80 & 0.67 & \cellcolor{FocusGold}5.53 & \cellcolor{FocusGold}\textbf{3.33} \\
15 & HWM-0 Preview & VLM-WAM & 32.81 & 82.60 & 80.00 & 30.67 & 28.67 & \cellcolor{FocusGold}1.53 & \cellcolor{FocusGold}0.00 \\
16 & VPP2-Preview & WAM & 31.40 & 87.53 & 85.33 & 11.47 & 10.00 & \cellcolor{FocusGold}1.80 & \cellcolor{FocusGold}0.00 \\
17 & InternW0-$\Delta$ & WAM & 30.77 & 78.07 & 74.67 & 20.80 & 18.67 & \cellcolor{FocusGold}2.67 & \cellcolor{FocusGold}0.00 \\
18 & Liber-0 Preview & VLM-WAM & 30.74 & 75.60 & 72.00 & 15.60 & 7.00 & \cellcolor{FocusGold}3.87 & \cellcolor{FocusGold}1.00 \\
19 & UniWAVE & WAM & 30.13 & 78.07 & 75.00 & 6.93 & 4.00 & \cellcolor{FocusGold}1.60 & \cellcolor{FocusGold}0.00 \\
20 & Liber-0 Lite & WAM & 29.24 & 76.93 & 73.00 & 4.40 & 3.00 & \cellcolor{FocusGold}3.27 & \cellcolor{FocusGold}1.00 \\
\hline
\rowcolor{OursBlue}
-- & \textbf{RIVE (ours)} & \textbf{E2A} & -- & \textbf{80.47} & \textbf{78.67} & \textbf{61.20} & \textbf{57.33} & \cellcolor{FocusGreen}\textbf{14.80} & \cellcolor{FocusGreen}\textbf{6.67}\\
\hline
\end{tabularx}
\end{table*}

\subsection{Training Objectives}
To make the planning state reflect both motion progress and task outcomes, we derive supervision at multiple timescales from expert demonstrations. We use simplified notation throughout and take weighted averages over valid annotations. We write $\rho$ for the smooth absolute error and $\ell$ for binary cross-entropy. A superscript $*$ marks a supervision target, a hat denotes a prediction, and subscripted $\lambda$ terms specify relative weights.

Let $A_t^*$ denote the expert action chunk and $\mathcal{K}$ the forward kinematics function that maps joint trajectories to end-effector positions. The action loss is
\begin{equation}
\begin{aligned}
 \mathcal{L}_{\mathrm{act}}={}&\rho(\hat A_t,A_t^*)\\
 &+\lambda_g\rho(\mathcal{K}(\hat A_t),\mathcal{K}(A_t^*)).
\end{aligned}
\end{equation}
The two terms constrain joint actions and end-effector paths, respectively, so that the policy preserves the spatial precision needed for grasping as it imitates joint motion.

To learn the subsequent effects of actions from video, we also predict object states and future motion. Let $Y_t$ collect object positions relative to the end effectors, the manipulated object's position at the end of the stage, and future end-effector displacements. Let $H_t$ be a set of binary labels for grasp state and manipulation type. The auxiliary prediction loss is
\begin{equation}
 \mathcal{L}_{\mathrm{state}}=
 \rho(\hat Y_t,Y_t^*)+\lambda_h\ell(\hat H_t,H_t^*).
\end{equation}
This objective connects current object relations to subsequent motion in the demonstration, helping the planner distinguish approach, grasp, and transport.

Beyond predicting motion, the executor must learn when to switch instructions. Let $d_t$ be the probability that the stage is complete, $n_k$ the probability that the current instruction requires outcome verification, and $v_t$ the probability that the object positions satisfy the goal relation. Given the corresponding labels $d_t^*,n_k^*,v_t^*$, the stage loss is
\begin{equation}
\begin{aligned}
 \mathcal{L}_{\mathrm{stage}}={}&\ell(d_t,d_t^*)+\lambda_n\ell(n_k,n_k^*)\\
 &+\lambda_v\ell(v_t,v_t^*).
\end{aligned}
\end{equation}
Completion supervision teaches the policy when a motion ends. Verification supervision uses successful placements, missed grasps, dropped objects, and placements in the wrong container to distinguish the end of a motion from achievement of the goal.

To ensure that all experts receive a training signal, we introduce a routing balance term. Let $\bar\alpha_j$ denote the mean weight of the $j$th routed expert in a training batch. Combining this term with the preceding losses gives the joint objective
\begin{equation}
\begin{aligned}
 \mathcal{L}={}&\mathcal{L}_{\mathrm{act}}
 +\lambda_s\mathcal{L}_{\mathrm{state}}
 +\lambda_c\mathcal{L}_{\mathrm{stage}}\\
 &+\lambda_r\sum_{j=1}^{K}(\bar\alpha_j-1/K)^2 .
\end{aligned}
\end{equation}
The final term encourages balanced expert use across a batch while allowing each decision to use a different combination of weights.

\begin{figure*}[t]
\centering
\includegraphics[trim=29 22 28 17,clip,width=\textwidth]{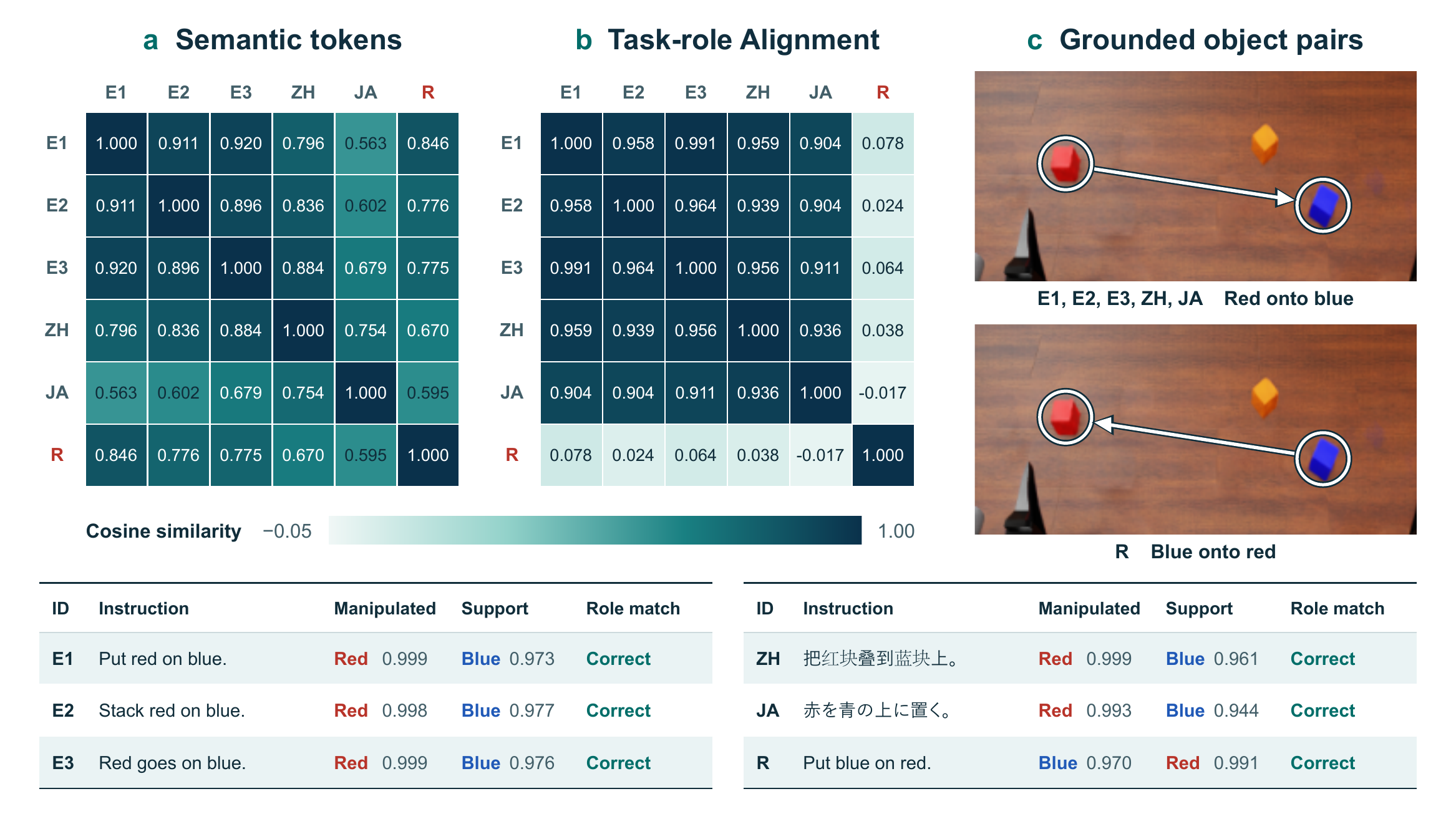}
\caption{\textbf{Paraphrases and role reversal in the same scene.} Given the same keyframe, E1, E2, E3, ZH, and JA specify placing the red block on the blue block. R specifies the reverse. (a) Cosine similarity between semantic vectors. (b) Similarity after reading out the manipulated and reference objects in role order. (c) Predicted roles projected onto the main view. Each object weight in the table sums the tracking weights near the corresponding candidate target.}
\label{fig:4}
\end{figure*}

\subsection{Closed-Loop Inference and Stage Transitions}
Before issuing the next action chunk, the executor estimates progress from the existing planning state and the latest proprioceptive observation. If the stage is nearly complete, it retains the current role assignment and checks the manipulated object's displacement from its starting point and its position relative to the goal. We average the completion probabilities, verification requirements, and verification probabilities separately across ensemble members. We retain $d_t,n_k,v_t$ for these three means. The transition score $s_t$ for stage $k$ is
\begin{equation}
 s_t=d_t\big[(1-n_k)+n_kv_t\big].
\end{equation}
When an instruction requires verification of a placement, a low verification probability suppresses the transition and gives the executor time to adjust.

If the transition criterion is met and another instruction remains, the executor reassigns roles for the next stage using the current view. Otherwise, the planner continues to track the current goal. The system averages the action chunks predicted by the ensemble members, executes the resulting chunk, and repeats the process with the next observation.

\section{Experiments}

\subsection{Experimental Setup}
How can we distinguish a policy's understanding of spatial layout, the order specified by language, and object identity? We organize the RoboDojo~\cite{dojo} tasks around these three abilities and evaluate performance at the level of both full episodes and individual object interactions.

\paragraph{Tasks and data.}
Standard stacking and language-guided stacking share grasping and placement motions but differ in the demands they place on instruction understanding. We use the standard variant of stacking to assess how the policy builds a stack from the given layout. Language-guided stacking also specifies a color order, so the same layout can call for different grasp targets. Each task uses 100 training layouts with demonstrations of all six permutations per layout.

Language-guided object sorting tests both instance identification and long-horizon execution. Several items of the same category can appear together. The policy must use spatial descriptions to select a specific instance and deliver it to the designated container. Sorting demonstrations cover 91 training layouts. Each of the three tasks uses 600 expert trajectories. For sorting, we also use dataset aggregation~\cite{dagger} to collect recovery segments after the policy deviates from the demonstrations.

\paragraph{Evaluation protocol and metrics.}
The main evaluation covers 375 episodes across three environment seeds. We apply the official scoring function to public RoboDojo layouts and report mean score and episode success rate. Mean score reflects task progress, while success requires meeting all task conditions. To separate object selection errors from execution failures, we also measure target matching rate, first-grasp accuracy, and correct basket placement rate. The corresponding tables and figure captions give the criteria.

\paragraph{Backbone.}
RIVE uses a frozen Qwen-Image-Edit~\cite{edit} backbone to extract instruction-dependent visual features. The recurrent planner in \fig{2} predicts action chunks.

\paragraph{Existing approaches.}
We select non-Agent methods by their overall RoboDojo simulation scores (\tab{main}). The baselines include VLAs that predict actions from observations and language, WAMs that jointly model scene changes and actions, and modular approaches that use vision-language models for high-level planning. We retain the officially reported results for each task.

\paragraph{Reference points and controls.}
We use the best result in each column among the selected methods as an empirical reference for measuring the gap between RIVE and published results on each task. To assess skill retention after joint training, we also use separately saved stacking and sorting policies as task-specific references. In paired evaluations on identical layouts, we vary the instruction matching head, the recovery training setup, or the number of routed experts.

\paragraph{Our method.}
In the main evaluation, RIVE shares one set of policy weights across all three tasks and takes stage instructions supplied in advance. For language-guided stacking, we generate instructions from the color order in the original request. Standard stacking and sorting use plans based on the first frame. The stacking plan specifies the stacking order, and the sorting plan specifies the items, destination baskets, and required handoffs between arms. The executor switches stages autonomously based on observations.

\begin{figure*}[t]
\centering
\includegraphics[trim=23 13 23 3,clip,width=\textwidth]{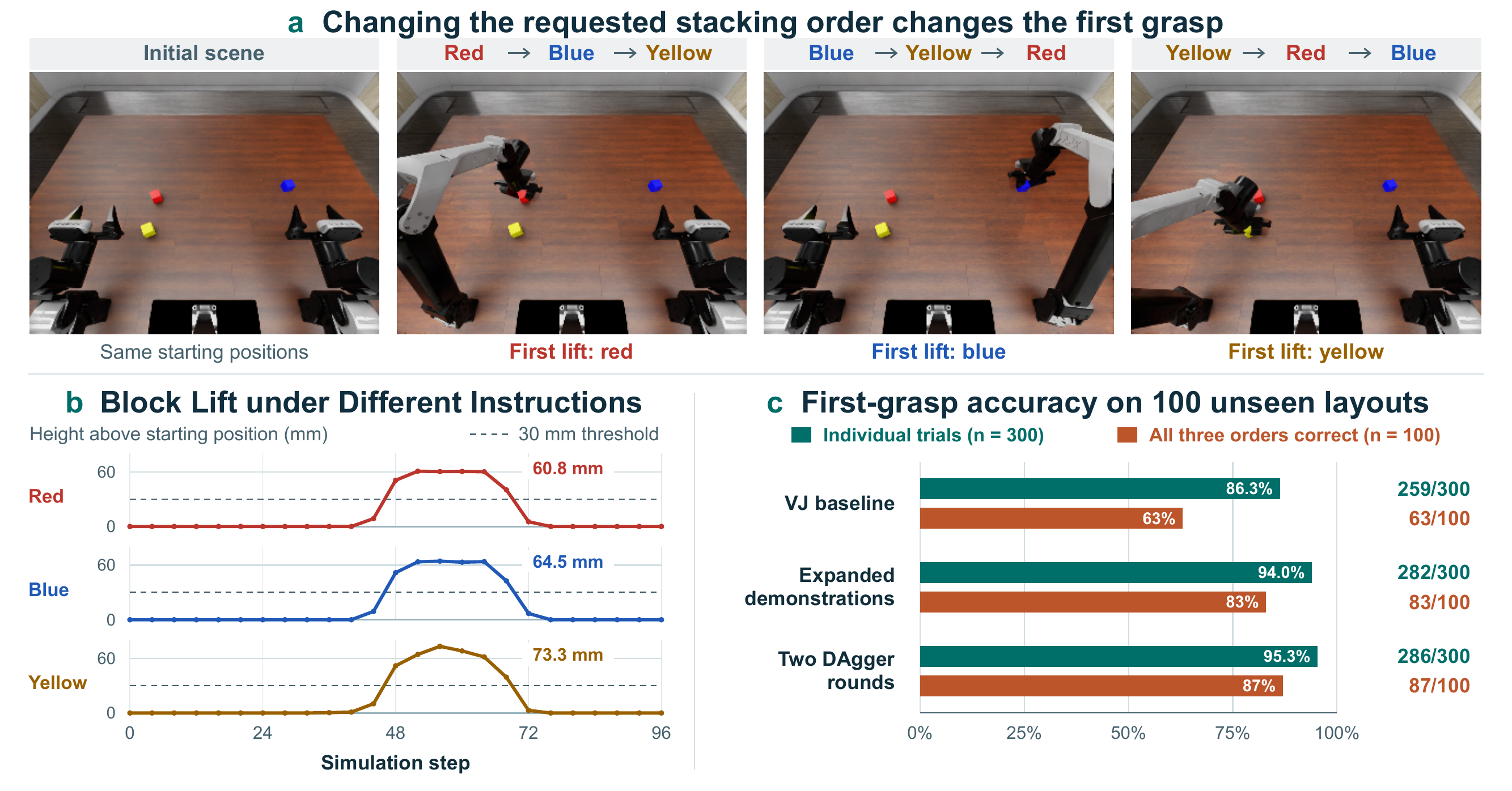}
\caption{\textbf{Effect of language instructions on the first grasp.} (a) We cyclically permute the requested stacking order from bottom to top while holding the initial block positions fixed. (b) We sample block heights every four steps. The dashed line marks the 30\,mm lift threshold. The first block to cross the threshold within the first 96 steps is the first grasped object. (c) Green shows first-grasp accuracy over 300 trials. Orange shows the fraction of layouts with a correct first grasp under all three instructions.}
\label{fig:5}
\end{figure*}

\subsection{Main Results by Task}
On which task does the shared policy show its strongest relative advantage? As \tab{main} shows, RIVE achieves its highest success rate on standard stacking, but its largest advantage over the published results is on language-guided object sorting. RIVE trails the best published methods on both stacking tasks. On sorting, its local score and success rate both exceed those of every listed method.

\paragraph{Spatial manipulation and instruction order.}
In standard stacking, several grasp orders can produce a valid stack. Language-guided stacking requires each manipulation to follow the specified order. Even a stable stack can violate the goal relation if the policy assigns the wrong roles. As shown in \tab{main}, RIVE's success rate on language-guided stacking is about 21 percentage points lower than on standard stacking. To separate order comprehension from subsequent control, we vary the instruction within the same layout (\fig{5}).

\paragraph{Instance identification and sequential transport.}
Compared with arranging blocks by color, sorting also requires distinguishing instances of the same category. The supplied stage instructions specify each item and its destination. RIVE can use spatial descriptions to distinguish instances and then maintain the association between each item and its target basket in object memory (\fig{2}, \tab{ground}). To distinguish basket selection from grasp execution, \tab{objects} reports lifts, basket destinations, and episode success separately.

\begin{table}[!ht]
\centering
\caption{\textbf{Item destinations in language-guided sorting.} We group episodes by item count. We sample every eight steps and count an item as lifted if it ever rises more than 30\,mm above its initial height at those samples. Correct and incorrect basket placements use final positions. Successes are reported over total episodes.}
\label{tab:objects}
\tstyle
\begin{tabularx}{\linewidth}{l|Y|Y|Y|Y|c}
\hline
\rowcolor{HeadBlue}Items/ep. & Total & Lifted & Correct & Wrong & Success\\
\hline
6 & 396 & 207 & 191 & 2 & 8/66\\
7 & 448 & 189 & 173 & 3 & 2/64\\
8 & 160 & 58 & 53 & 1 & 0/20\\
\hline
\rowcolor{OursBlue}\textbf{Total} & 1,004 & 454 & \textbf{417} & 6 & 10/150\\
\hline
\end{tabularx}
\end{table}

Of the items that ended up in a basket, 98.58\% reached the designated basket. Across all items, the correct placement rate was 41.53\%. \tab{objects} shows that the fraction of items lifted decreases with each increase in the number of items per episode, while placements in the wrong basket remain rare. A single stalled grasp can prevent the robot from attempting subsequent items. This makes full episodes difficult to complete even when most items that reach a basket go to the right one.

\subsection{Visual Correspondence and Instruction Grounding}
How does the sorting policy distinguish similar-looking objects in new layouts? We first examine whether frozen features consistently identify the same instance. We then test whether spatial relations expressed in language help the executor select the target among items of the same category.

\paragraph{Cross-frame correspondence.}
As shown in \fig{3}a, the initial reference feature elicits responses at several locations once the gripper partially occludes the white block. Panels b and c of \fig{3} compare peak response locations and feature similarities across regions, respectively. Vision-language features respond more strongly on average to the same object than to other objects, but the peak can fall away from the object center. Diffusion features exhibit a different pattern with depth. Localization error decreases, yet the similarity gap between the target and other instances also narrows. Together, these trends explain why object association uses both appearance and position.

\begin{table}[!ht]
\centering
\caption{\textbf{Target localization and placement.} We use 16 layouts each for the training and unseen sets. A prediction matches if the designated object is the closest object to the predicted point and its center lies within 30\,mm of that point. The last column counts items placed in the correct basket on unseen layouts.}
\label{tab:ground}
\tstyle
\begin{tabularx}{\linewidth}{X|c|c|c}
\hline
\rowcolor{HeadBlue}Setting & Train matches & Unseen matches & Correct\\
\hline
Original policy & 73/120 & 63/107 & 23/107\\
Updated head & 116/120 & 101/107 & 18/107\\
\rowcolor{OursBlue}Readapted executor & \multicolumn{2}{c|}{Same updated head} & \textbf{40/107}\\
\hline
\end{tabularx}
\end{table}

\paragraph{Selecting among instances of the same category.}
We freeze the perception network and wrist localization module and train the instruction matching head to distinguish targets in the same scene. Pairing the same image with instructions referring to different instances encourages the head to use left-to-right order and neighborhood relations. As shown in \tab{ground}, the matching rate on unseen layouts reaches 94.39\%, within about 2.3 percentage points of the rate on training layouts. The execution comparisons in the table reveal that replacing the matching head alone actually reduces the number of correct placements. The localization gains translate into better placement only after the executor adapts to the new position estimates.

\begin{figure*}[t]
\centering
\includegraphics[trim=14 41 11 15,clip,width=\textwidth]{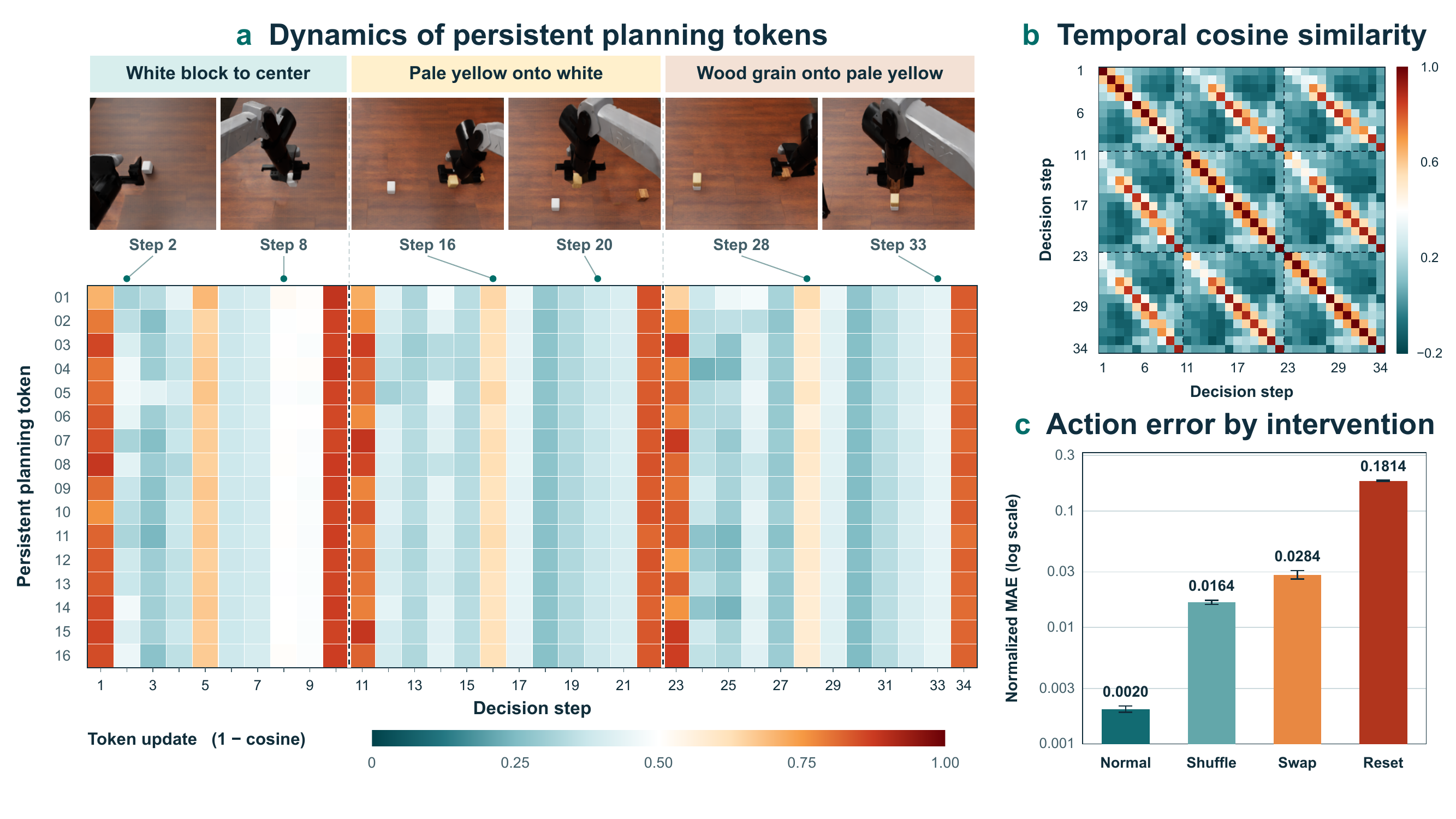}
\caption{\textbf{Planning state dynamics and single-step interventions.} (a) Cosine distance between each planning vector before and after an update in layout 58, averaged over four ensemble members. Dashed lines mark instruction changes in the demonstration. (b) Pairwise similarities between updated states across 100 trajectories. (c) Normalized mean absolute error of the next action chunk after perturbing the input state once. The vertical axis is logarithmic. Error bars show 95\% intervals obtained by resampling trajectories. We use 31 within-stage decisions per trajectory and resample trajectories 10,000 times.}
\label{fig:6}
\end{figure*}

\subsection{From Language Interventions to Grasp Selection}
In a fixed scene, can the policy retain its target when the wording changes and select a different object when the intent changes? Following the distinction between wording and intent in panels a and b of \fig{1}, we first compare role assignments on the same keyframe and then examine the first grasp during closed-loop execution.

\paragraph{Paraphrases and role reversal.}
In \fig{4}a, the range of semantic similarities between paraphrases overlaps with that for reversed instructions. Two instructions can share every color word while requesting opposite actions. Once we order the manipulated and reference objects by role, the minimum similarity between paraphrases in the figure is 0.904, while the maximum similarity to the reversed instruction is 0.078 (\fig{4}b). The selected objects also switch roles accordingly (\fig{4}c).

\paragraph{First grasps in a fixed layout.}
In a separate stacking experiment, we cyclically permute the color order so that each block takes a turn as the first grasp target. A policy that always selects a fixed image location cannot satisfy all three instructions in the same layout. Panels a and b of \fig{5} show how the first block lifted changes with the instruction. With recovery training, the policy grasps the correct block first for all three orders on 87\% of unseen layouts (\fig{5}c). This metric requires the policy to vary its choices systematically with language in the same scene.

\subsection{Layout Generalization and Multitask Skill Retention}
Do similar first-grasp accuracies imply similar episode success rates? How well does the policy retain its original skills after joint adaptation? We conduct paired comparisons on unseen layouts and on a fixed multitask development set, respectively.

\begin{table}[!ht]
\centering
\caption{\textbf{Stacking performance on training and unseen layouts.} Each cell lists the number of successes on training layouts followed by unseen layouts. Each set contains 100 layouts. We test three first-grasp orders per layout and measure episode success using the original order.}
\label{tab:gap}
\tstyle
\begin{tabularx}{\linewidth}{>{\hsize=1.4\hsize\linewidth=\hsize}X|>{\hsize=.8\hsize\linewidth=\hsize}Y|>{\hsize=.8\hsize\linewidth=\hsize}Y}
\hline
\rowcolor{HeadBlue}\textbf{Metric} & More demos & With recovery\\
\hline
First grasp (300 trials) & 283 / 282 & \cellcolor{FocusGold}291 / 286\\
All orders (100 layouts) & 84 / 83 & \cellcolor{FocusGold}91 / 87\\
\rowcolor{OursBlue}\textbf{Success (100 episodes)} & 29 / 33 & \cellcolor{FocusGreen}\textbf{58 / 54}\\
\hline
\end{tabularx}
\end{table}

\paragraph{From first grasp to episode success.}
As \tab{gap} shows, the two training settings yield similar first-grasp accuracies on unseen layouts, yet episode success rates differ by 21 percentage points. After the first grasp, the arm must place the object stably and start the next manipulation from the resulting stack. Recovery demonstrations cover states off the expert path and can therefore help the robot continue the sequence at this point. With recovery training, the episode success rate differs by 4 percentage points between unseen and training layouts.

\begin{table}[!ht]
\centering
\caption{\textbf{Joint policies and task-specific references.} We vary the number of routed experts per layer over 56 development episodes, holding layouts, instructions, the recovery cache, and training steps fixed. The last column counts episodes gained and lost by the four-expert policy relative to the two-expert policy.}
\label{tab:moe}
\tstyle\setlength{\tabcolsep}{2pt}
\begin{tabularx}{\linewidth}{>{\raggedright\arraybackslash}X|c|c|c|c}
\hline
\rowcolor{HeadBlue}\textbf{Task} & Separate & \shortstack{\strut Two\\experts} & \shortstack{\strut Four\\experts} & Gain/loss\\
\hline
Standard stacking & 14/20 & 14/20 & \cellcolor{OursBlue}14/20 & 0/0\\
Language-guided stacking & 14/20 & 11/20 & \cellcolor{FocusGreen}\textbf{13/20} & \gain{2}/0\\
Object sorting & 1/16 & 2/16 & \cellcolor{FocusGold}1/16 & 0/\loss{1}\\
\hline
\end{tabularx}
\end{table}

\paragraph{Skill retention in the shared policy.}
As shown in \tab{moe}, the shared policy matches the task-specific references in the number of successful episodes on standard stacking and sorting. It completes one fewer episode on language-guided stacking. Comparing the two joint policies, adding routed experts preserves every previously successful language-guided stacking layout and yields two additional successes. In sorting, one previously successful episode becomes a failure. Gains vary across tasks, and episode-level pairing reveals changes that cancel out in aggregate success counts.

\subsection{How Planning History Affects Actions}
With the current observation and instruction fixed, does planning history still affect the next action chunk? In panels a and b of \fig{6}, adjacent states within a stage are similar. States change sharply at the instruction boundaries specified by the demonstration as a result of the reset in Eq.~\eqref{eq:reset}. To distinguish temporal progress from the specific history of a manipulation, we intervene only on the planning state within a stage.

We hold the images, proprioception, instruction, and object tracks fixed. We then shuffle the slots of the input state $P_t^{\rm in}$, replace it with the state at the same time in a different layout, or reset it. Each intervention affects a single decision before we resume the original trajectory. We divide the absolute difference between predicted and expert actions by the training set standard deviation of each action dimension. We then average over the action chunk, decision points within each trajectory, and trajectories, in that order.

As shown in \fig{6}c, all three interventions increase action error. Resetting the state has the largest effect, raising the mean error from 0.00198 to 0.18136. Replacing the state across layouts preserves progress through the demonstration but produces a larger error than shuffling slots within the current trajectory. This suggests that the planning state encodes information specific to the current manipulation history that is difficult to recover from timing within the stage alone.

\subsection{Policy Adaptation and Inference Cost}
\label{sec:latency}
How much computation does joint adaptation require when reusing the editor, and can the executor produce the next action chunk in time? \tab{latency} reports the compute cost of joint adaptation and the latency of action generation in a single environment.

\begin{table}[!ht]
\centering
\caption{\textbf{Joint adaptation cost and single-GPU action generation latency.} We train one ensemble member on each of four A100 GPUs and replay one language-guided stacking trajectory on a single A100 for inference. After three warm-up chunks, we time each chunk from image preprocessing until the averaged actions return to the CPU, synchronizing the GPU at both ends. Each chunk contains eight steps, giving a budget of 320\,ms at 25\,Hz.}
\label{tab:latency}
\tstyle
\begin{tabularx}{\linewidth}{X|Y}
\hline
\rowcolor{HeadBlue}\textbf{Metric} & \textbf{RIVE}\\
\hline
Joint adaptation per member & 6,000 steps\\
Parallel training time & 11 min 08 s\\
\rowcolor{OursBlue}Total compute & \textbf{0.74 GPU-hours}\\
\hline
\multicolumn{2}{l}{\itshape Single-environment inference (chunk counts in parentheses)}\\
\hline
First chunk (1) & 288.18\,ms\\
Within-stage mean (20) & 240.04\,ms\\
Stage transition mean (2) & 298.99\,ms\\
\hline
Mean latency & 247.26\,ms\\
P95 latency & \cellcolor{FocusGreen}\textbf{298.91\,ms}\\
Maximum latency & 299.07\,ms\\
Chunks within budget & 23/23\\
\hline
\rowcolor{OursBlue}\textbf{Action throughput} & \textbf{32.35 steps/s}\\
\hline
\end{tabularx}
\end{table}
\paragraph{Joint adaptation.}
Freezing the backbone lets us reuse the same visual features across training epochs without rerunning the editor at each policy update. When we reuse existing weights and cached recovery data, joint adaptation across all three tasks takes approximately 0.74 GPU-hours (\tab{latency}). This figure covers policy training. Demonstration collection and visual feature extraction take place beforehand.

\paragraph{Action generation.}
Although training uses cached features, the executor extracts fresh features from the current image at every decision. Switching stages also requires verifying the outcome of the previous instruction and grounding objects for the new one. Reusing detections from the same frame reduces redundant computation. As shown in \tab{latency}, stage transitions have the highest mean latency. All measured action chunks finish within the time budget, with an overall throughput of 32.35 steps per second.

\section{Conclusion}
Image editors can depict how a scene changes in response to a language instruction. RIVE brings this capability to robot control. Its Edit-to-Action architecture maps the manipulated and reference objects in each instruction to specific instances, allowing natural language to directly influence the robot's choice of target. In the same scene, changing only the order specified by the instruction changes which object the robot grasps first. Even when the layout changes, the policy can identify the designated instance among objects of the same category. By reusing the frozen editor's pretrained knowledge and cached features, RIVE adapts jointly to multiple tasks at low training cost. The joint policy sorts objects while retaining most of its stacking skills. The recurrent planner adjusts the duration of each stage based on visual feedback, and action generation on a single GPU meets the real-time control budget even during instruction changes.

\clearpage
\balance
\end{document}